\documentclass[letterpaper]{article} 
\usepackage{aaai2027}  
\usepackage[hyphens]{url}  
\usepackage{graphicx} 
\usepackage{natbib}  
\usepackage{caption} 
\usepackage{algorithm}
\usepackage{algorithmic}

\usepackage{amsmath,amsfonts}
\usepackage{array}
\usepackage[caption=false,font=normalsize,labelfont=sf,textfont=sf]{subfig}
\usepackage{textcomp}
\usepackage{verbatim}
\usepackage{amssymb} 
\usepackage{amsthm}
\usepackage{multirow} 
\usepackage[table]{xcolor}
\usepackage{arydshln}
\usepackage{enumerate}
\usepackage{colortbl}
\usepackage{marvosym}
\definecolor{lighty}{RGB}{252,245,222} 
\definecolor{lightg}{RGB}{232,245,232}

\usepackage{newfloat}
\usepackage{listings}
\DeclareCaptionStyle{ruled}{labelfont=normalfont,labelsep=colon,strut=off} 
\floatstyle{ruled}
\newfloat{listing}{tb}{lst}{}
\floatname{listing}{Listing}

\usepackage{booktabs}

\title{LoopWriter: Closed-Loop Requirement Learning for Generative Writing via\\ Keypoint Mining and Ontology Evolution}
\author{
    Jihao Zhao, Shuaishuai Zu, Chunlai Zhou, Peng Liu, Biao Qin\corresponding
}
\affiliations{
    School of Information, Renmin University of China, Beijing, China\\
    \{zhaojihao, zushuaishuai, czhou, cs\_liupeng, qinbiao\}@ruc.edu.cn
}

\begin{document}

\maketitle

\begin{abstract}
Generative writing requires models to infer objectives and constraints that are only partially expressed in a prompt and that vary across contexts while recurring across related tasks. Direct generation leaves these requirements implicit, while existing guidance commonly remains fixed in model parameters or confined to individual prompts. We formulate writing as requirement learning at two coupled levels and introduce \textbf{LoopWriter}, a closed loop framework that represents prompt specific objectives as instance keypoints and recurring requirements as meta keypoints organized in a task ontology. For each prompt, LoopWriter mines and retrieves instance keypoints, reconciles them with prior knowledge, and updates a reusable memory according to verification evidence. Validated regularities are incorporated into the ontology, which in turn supports prompt reinterpretation and missing keypoint construction when current guidance is incomplete. We further train \textbf{LoopWriter-4B} through reinforcement learning with reliability weighted keypoint rewards, enabling the model to reliably realize the selected requirements during generation. Experiments on WritingBench and HelloBench show that LoopWriter-4B achieves the highest overall scores among the evaluated systems. Further analyses show consistent model rankings across evaluators and performance comparable to human curated guidance across responders. These findings support the value of explicit, reusable task representations for generative writing.
\end{abstract}

\begin{links}
    \link{Code}{https://github.com/Robot2050/LoopWriter}
\end{links}



\section{Introduction}
Generative writing is a fundamental capability of large language models (LLMs) in productivity applications, including report writing, narrative creation, legal drafting, educational content generation, and marketing copywriting \cite{baughman2024large,schmidgall2025agent}. Unlike tasks such as mathematics or programming that often admit determinate solutions, writing permits multiple valid responses to the same prompt, and no single reference answer can verify an output \cite{pillutla2021mauve}. This multiplicity arises from requirements specific to the immediate communicative context as well as conventions shared across related writing tasks. Producing a satisfactory response therefore requires globally coordinated decisions over topic interpretation, discourse structure, stylistic expression, logical progression, and instruction satisfaction \cite{lin2023survey}. Yet prevailing prompt to text inference couples requirement interpretation with textual realization, allowing early misinterpretations of underspecified prompts to propagate into fluent but globally misaligned responses and leaving the underlying requirements neither explicit nor revisable across tasks \cite{kenthapadi2024grounding,xu2025decider}.

Existing approaches address this limitation along three directions. First, additional training on curated or synthetically generated long form data encodes useful writing patterns and task conventions in model parameters \cite{pham2024suri,bai2024longwriter,wu2025writingbench}. Although effective, the acquired knowledge remains implicit and largely fixed after training, while synthetic supervision may inherit the biases, omissions, and quality limitations of its source models \cite{dai2024neural,shumailov2024ai}. Second, inference time methods externalize intermediate reasoning through outlines, plans, critiques, or reflections \cite{shinn2023reflexion,lee2025navigating}. These representations can improve an individual response, but they are commonly reconstructed for each prompt and discarded afterward. Third, methods based on rubrics and criteria introduce explicit quality dimensions for evaluation, selection, or iterative revision \cite{zheng2023judging,liu2023g,pu2025judge}. Their criteria are generally defined in advance for an entire task collection or generated independently for a particular prompt. Across these approaches, guidance for individual prompts has limited persistence, while reusable writing knowledge is largely encoded in fixed parameters or predefined criteria. Feedback can improve the current response, but there is limited support for using it to revise the requirements available to subsequent tasks.

The flexibility of generative writing can therefore be represented at two coupled levels. For an individual prompt, latent communicative goals and contextual constraints are translated into \emph{instance keypoints} that specify concrete and verifiable objectives. Across prompts, recurring regularities among these keypoints are consolidated into \emph{meta keypoints}, whose semantic relations constitute a task ontology. Instance keypoints ground abstract task knowledge in concrete contexts and provide evidence of its utility, whereas meta keypoints capture transferable regularities and support the resolution of incomplete or ambiguous requirements. Feedback connects these levels by revising reusable task knowledge through evidence from individual writing outcomes. Requirements can thus be instantiated for a new prompt, assessed during generation, and consolidated across contexts as their supporting evidence accumulates.

Building on this formulation, we introduce \textbf{LoopWriter}, a closed loop framework that maintains and evolves writing requirements at both levels. Given a prompt, LoopWriter derives \textbf{instance keypoints} through the open, axial, and selective coding procedures of Grounded Theory \cite{glaser2017discovery,corbin2014basics}. A dynamic controller retrieves relevant keypoints from prior instances, reconciles them with newly inferred requirements, and updates the keypoint memory according to verification evidence. Regularities supported across instances are consolidated into meta keypoints and organized in a \textbf{task ontology} that preserves their semantic relations and supporting evidence. When retrieved keypoints do not fully specify a new task, the ontology guides prompt reinterpretation and the construction of missing keypoints. Selected keypoints condition response generation, while verification assesses their validity and guides updates to the memory and ontology.

Effective use of this representation also requires the writer to reliably realize the selected keypoints. We therefore train \textbf{LoopWriter-4B} through reinforcement learning with reliability weighted keypoint rewards, aligning its generation behavior with the representation used during inference. On WritingBench \cite{wu2025writingbench} and HelloBench \cite{que2024hellobench}, LoopWriter-4B achieves the highest overall scores among the evaluated systems, at 0.871 and 0.749, respectively. Ablation studies support the complementary roles of instance guidance and ontology evolution. Further analyses show consistent rankings across evaluators and performance comparable to human curated guidance across responders, supporting the value of task representations that accumulate verified knowledge across writing instances. Our contributions are as follows:
\begin{itemize}
\item We formulate generative writing as a two level requirement learning problem that connects instance keypoints derived for a particular prompt with meta keypoints consolidated across prompts in a task ontology. This formulation enables writing requirements to be inferred, verified, and accumulated through a unified process.
\item We develop \textbf{LoopWriter}, which realizes this formulation through keypoint induction, evidence based memory revision, and ontology guided requirement completion. We further instantiate the framework with \textbf{LoopWriter-4B}, a compact writer trained through reinforcement learning to follow the evolving task representation used during inference.
\item Experiments on WritingBench and HelloBench demonstrate improvements over several general purpose and specialized writing baselines. Further analyses show consistent rankings across evaluators and performance comparable to human curated guidance across responders.
\end{itemize}

\section{Related Work}

\subsection{Generative Writing and Inference Guidance}
Generative writing has been improved mainly through post training and inference guidance. Suri~\cite{pham2024suri} strengthens adherence to complex instructions through I-ORPO, while LongWriter~\cite{bai2024longwriter} and WritingBench-7B~\cite{wu2025writingbench} improve reliable output length and domain coverage through large scale writing supervision. SuperWriter~\cite{wu2025superwriter} introduces planning and reflection into generation, and LongWriter-Zero~\cite{wu2025longwriter} optimizes writing behavior through composite rewards. At inference, planning and outline refinement improve discourse organization~\cite{yao2019plan,lee2025navigating,xiong2025beyond}, while controllable decoding and reflection provide explicit constraint enforcement and iterative revision~\cite{xu2025decider,shinn2023reflexion}. These studies establish the value of structured guidance. Training encodes writing regularities in model parameters, while inference procedures usually construct guidance for individual prompts. Requirements identified for individual prompts therefore rarely become validated knowledge that can inform later tasks.

\subsection{Evaluation and Reward Optimization}
Evaluation research provides a more explicit representation of writing quality. LLM judge protocols enable scalable assessment but remain subject to systematic biases~\cite{zheng2023judging}, while rubric based evaluators improve agreement with human judgments by decomposing quality into predefined dimensions~\cite{liu2023g,pu2025judge}. Such criteria are commonly fixed across a task or reconstructed for each prompt, with limited mechanisms for revision through accumulated evidence. Reward based methods learn from human preferences over complete responses~\cite{ouyang2022training,rafailov2023direct}, while mathematics and code benefit from exact signals such as answer matching and execution results~\cite{shao2024deepseekmath,guo2025deepseek,zeng2025acecoder}. Writing lacks a comparable oracle because its requirements vary across prompts and interact at the response level. Holistic judgments provide limited attribution, while fixed composite rewards offer limited flexibility in weighting criteria for each task~\cite{wu2025longwriter}. Reliable optimization therefore requires reward signals that remain specific to the prompt, decomposable by requirement, and revisable through evidence collected across instances.

\begin{figure*}[t]
    \centering
    \includegraphics[width=0.98\textwidth]{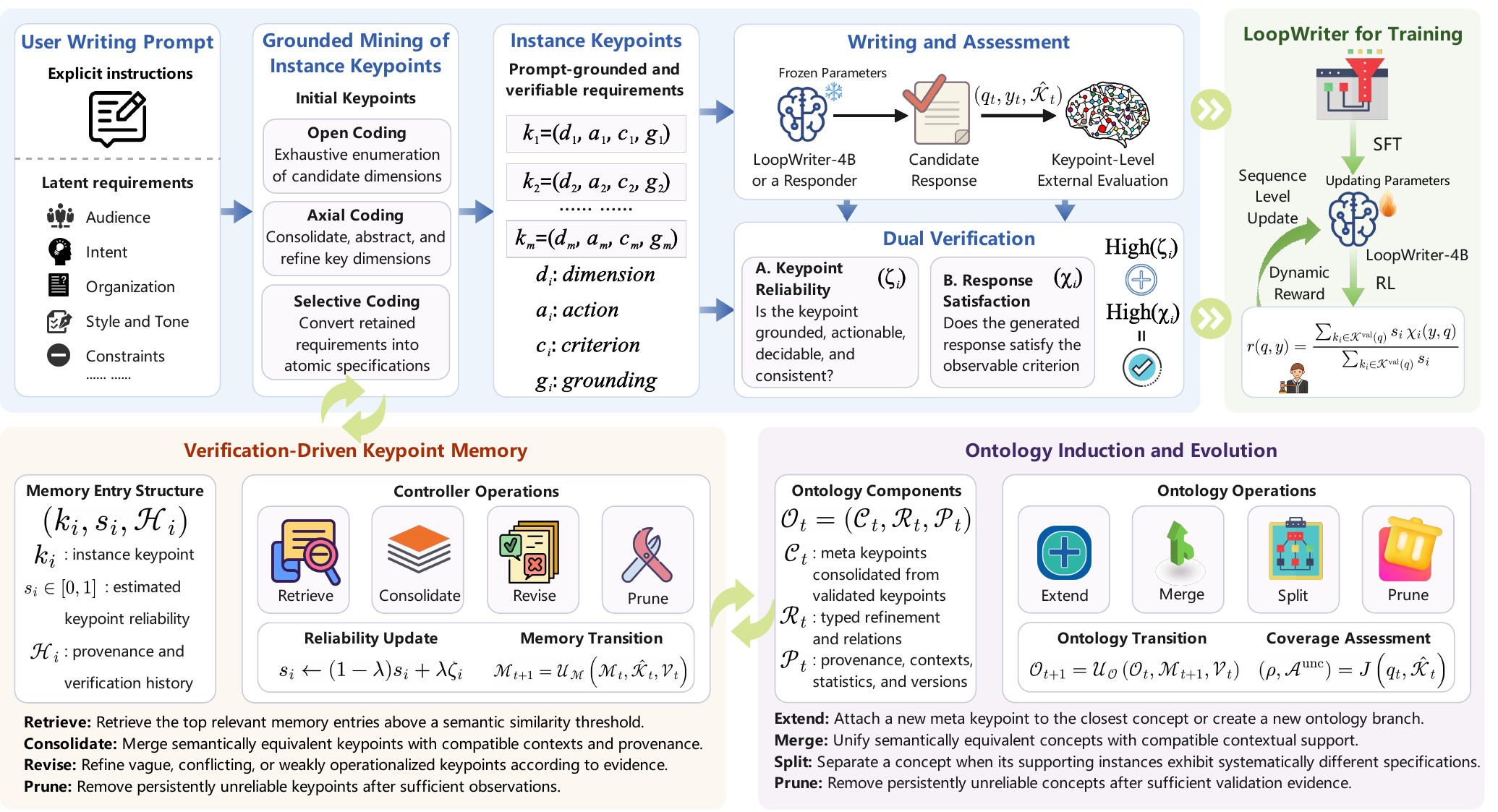}
    \caption{Overview of LoopWriter: Prompt-specific requirements are learned through instance keypoint mining and memory updates, while validated regularities are abstracted into meta keypoints for task ontology evolution.}
    \label{fig:framework}
\end{figure*}

\section{The LoopWriter Framework}
\label{sec:framework}

\subsection{Problem Formulation and Overview}
We formulate generative writing as two-level requirement learning. For each prompt, instance keypoints translate latent communicative goals and contextual constraints into concrete, verifiable objectives. Across prompts, validated regularities are consolidated into meta keypoints, whose semantic relations form a task ontology. Instance keypoints retain contextual specificity, whereas meta keypoints encode transferable requirement knowledge. Given a sequence of writing prompts $\{q_t\}_{t=1}^{T}$, the framework constructs a working set $\hat{\mathcal{K}}_t$ for each prompt, conditions a writer $\pi_\theta$ on this representation, verifies response satisfaction and keypoint validity, and uses the evidence to update the knowledge available to later tasks. During training and online operation, this evidence updates the shared task representation.

An instance keypoint is an atomic, actionable unit of writing task knowledge,
\begin{equation}
\label{eq:keypoint}
k_i=(d_i,\;a_i,\;c_i,\;g_i),
\end{equation}
where $d_i$ identifies a requirement dimension, $a_i$ specifies a compositional action, $c_i$ defines an observable satisfaction criterion, and $g_i$ records the prompt or ontology evidence supporting the requirement. The grounding $g_i$ connects the requirement to its source, while $c_i$ provides an explicit basis for generation, verification, and learning. The controller stores instance keypoints in memory $\mathcal{M}_t$ and meta keypoints in ontology $\mathcal{O}_t$ (Figure~\ref{fig:framework}). For prompt $q_t$, the generation and update cycle is
\begin{equation}
\label{eq:transition}
\begin{aligned}
\mathcal{K}^{\mathrm{mine}}_t
&=\mathcal{F}_{\mathrm{mine}}(q_t,\mathcal{O}_t),\\
\mathcal{K}^{\mathrm{ret}}_t
&=\operatorname{Retrieve}(\mathcal{M}_t,q_t),\\
\hat{\mathcal{K}}_t
&=\operatorname{Compose}
(q_t,\mathcal{K}^{\mathrm{mine}}_t,
\mathcal{K}^{\mathrm{ret}}_t,\mathcal{O}_t),
\\
y_t
&\sim\pi_\theta(\cdot\mid q_t,\hat{\mathcal{K}}_t),\\
\mathcal{V}_t
&=\operatorname{Verify}(q_t,y_t,\hat{\mathcal{K}}_t),\\
(\mathcal{M}_{t+1},\mathcal{O}_{t+1})
&=\mathcal{U}(\mathcal{M}_t,\mathcal{O}_t,
\hat{\mathcal{K}}_t,\mathcal{V}_t).
\end{aligned}
\end{equation}

\subsection{Grounded Mining of Initial Keypoints}
\label{sec:mining}
Given a writing prompt $q$, the mining module makes its latent requirement structure explicit by constructing an initial set of prompt-grounded instance keypoints, denoted by $\mathcal{K}^{\mathrm{mine}}(q)$. We adopt the progression of open, axial, and selective coding from Grounded Theory~\cite{glaser2017discovery,corbin2014basics} as a procedural template. The three stages enumerate candidate requirements, establish relations and consolidate overlap, and convert the retained concepts into operational specifications. Each stage produces an inspectable representation:
\begin{equation}
q \rightarrow \mathcal{U}^{\mathrm{cand}}(q)
\rightarrow \mathcal{U}^{\mathrm{core}}(q)
\rightarrow \mathcal{K}^{\mathrm{mine}}(q).
\end{equation}

\textbf{Open coding: requirement enumeration.}
The model examines the prompt for communicative intent, audience, genre, content scope, organization, style, format, explicit constraints, and likely failure modes. It produces
\begin{equation}
\mathcal{U}^{\mathrm{cand}}(q)=\{(u_j,g_j)\}_{j=1}^{N},
\end{equation}
where $u_j$ is a candidate requirement and $g_j$ is the span or implication in $q$ that supports it. This stage prioritizes coverage and permits overlap, while requiring every candidate to remain grounded in the prompt.

\textbf{Axial coding: relation and consolidation.}
The controller groups semantically related candidates, merges duplicates, identifies dependencies, and removes items with negligible marginal coverage. The resulting $\mathcal{U}^{\mathrm{core}}(q)$ covers explicit instructions and principal latent requirements with limited redundancy. When candidates conflict, explicit prompt evidence takes precedence, and alternatives supported by different contexts remain separate. Each retained concept preserves its grounding, allowing every consolidation decision to be traced to the prompt.

\textbf{Selective coding: operationalization.}
For every $(u_i,g_i)\in\mathcal{U}^{\mathrm{core}}(q)$, the model constructs $(d_i,a_i,c_i,g_i)$. The action $a_i$ must describe a decision available during composition, and $c_i$ must be decidable from identifiable textual evidence. Criteria are also encouraged to cover distinct aspects of the response. The resulting specification links a writing decision to an observable criterion and its supporting evidence. The writer, verifier, memory controller, ontology, and reward function all use this shared requirement representation.

\subsection{Verification-Driven Keypoint Memory}
Each memory entry is a tuple $(k_i,s_i,\mathcal{H}_i)$ that couples an instance keypoint with its estimated reliability $s_i\in[0,1]$ and a provenance record $\mathcal{H}_i$ containing source prompts, versions, application contexts, and verification evidence. Using a shared text encoder, the controller retrieves the top $m$ entries above a similarity threshold $\eta$ and reconciles them with $\mathcal{K}^{\mathrm{mine}}(q)$ to form $\hat{\mathcal{K}}(q)$. Consolidation follows a fixed precedence order. Explicit prompt constraints take priority over prompt derived implications, which take priority over retrieved knowledge. Retrieved entries supply additional requirements for underspecified tasks.

Verification operates at the keypoint level, preserving a direct correspondence between each requirement and its evidence. For every deployed keypoint $k_i$, an external evaluator returns $\nu_i=(\chi_i,\zeta_i,h_i)$, where $\chi_i=x_i/x_i^{\max}\in[0,1]$ measures how well the response satisfies the associated rubric, while $\zeta_i\in[0,1]$ assesses whether the keypoint itself is grounded in the prompt, applicable to the current context, internally consistent, and operationally decidable. The structured diagnosis $h_i$ attributes deficiencies to the response, the keypoint specification, or its contextual applicability, and records supporting evidence and a proposed correction. Keypoint reliability accumulates validity evidence:
\begin{equation}
\label{eq:reliability}
s_i \leftarrow (1-\lambda)s_i+\lambda\zeta_i.
\end{equation}

The two scores distinguish response quality from requirement validity. A low $\chi_i$ paired with a high $\zeta_i$ identifies a valid but unmet requirement that provides a corrective signal to the writer. The validity evidence contributes to the accumulated reliability estimate, while the satisfaction score identifies what the writer needs to improve. Persistently low $\zeta_i$ indicates weak grounding, ambiguity, conflict, or contextual mismatch and triggers review of the keypoint specification and its supporting evidence.

Newly mined keypoints and ontology derived keypoints remain provisional until they receive sufficient validation evidence. The update operator then \emph{consolidates} semantically equivalent entries with compatible provenance, \emph{revises} entries whose evidence reveals vague or conflicting specifications, and \emph{prunes} entries that remain below $\delta_{\mathrm{p}}$ after a minimum number of observations. All operations retain provenance and earlier versions. Formally,
\begin{equation}
\mathcal{M}_{t+1}
=\mathcal{U}_{\mathcal{M}}
(\mathcal{M}_t,\hat{\mathcal{K}}_t,\mathcal{V}_t).
\end{equation}
These updates accumulate requirement knowledge for subsequent prompts. The stored provenance connects each revised requirement to the contexts and verification evidence that support its reuse.

\subsection{Ontology Induction and Evolution}
\label{sec:ontology}
A memory of individual entries supports retrieval but does not represent relations among recurring requirements. LoopWriter therefore maintains a task ontology
\begin{equation}
\mathcal{O}_t=(\mathcal{C}_t,\mathcal{R}_t,\mathcal{P}_t),
\end{equation}
where $\mathcal{C}_t$ contains meta keypoints consolidated from validated instance keypoints, $\mathcal{R}_t$ contains typed refinement and dependency relations, and $\mathcal{P}_t$ maps every concept and relation to its source keypoints, contexts, validation statistics, and versions. Each meta keypoint stores a normalized specification and aggregate reliability. Together, these elements express reusable requirement concepts and their relations while preserving the instance evidence from which they were induced.

Only validated memory entries are eligible for ontology evolution. Four operators maintain its structure. \emph{Extend} attaches a new concept to the closest compatible node or creates a new branch. \emph{Merge} unifies semantically equivalent nodes with compatible contexts. \emph{Split} separates a node when its supporting instances exhibit systematically different specifications. \emph{Prune} removes persistently unreliable concepts after sufficient observations. Each operation preserves provenance and increments the affected version, yielding
\begin{equation}
\mathcal{O}_{t+1}
=\mathcal{U}_{\mathcal{O}}
(\mathcal{O}_t,\mathcal{M}_{t+1},\mathcal{V}_t).
\end{equation}

Retrieved meta keypoints already inform mining as prior knowledge, and the ontology is consulted again when the current working set leaves salient requirement concepts uncovered. The evaluator assesses semantic coverage of the prompt requirements and returns
\begin{equation}
\big(\rho,\mathcal{A}^{\mathrm{unc}}\big)
=J\big(q,\hat{\mathcal{K}}(q)\big),
\end{equation}
where $\rho\in[0,1]$ estimates the fraction of salient requirement aspects covered by the working set and $\mathcal{A}^{\mathrm{unc}}$ lists the aspects judged uncovered. If $\rho$ falls below $\tau_{\mathrm{cov}}$, the controller locates the closest meta keypoints in $\mathcal{O}$, follows their refinement and dependency relations, and constructs instance keypoints for the uncovered aspects. Constructed keypoints follow the same precedence rules as mined and retrieved requirements. Validated proposals subsequently return to memory and may support later ontology updates, completing the reciprocal process between instance evidence and task knowledge.

\subsection{LoopWriter-4B: Learning from Closed-Loop Requirement Representations}
\label{sec:training}
The framework can guide different responders, but models may struggle to maintain fidelity to specifications comprising multiple keypoints across long-form generation. Using the evolved task representation therefore requires the writer to learn how to realize the selected requirements faithfully. We instantiate this writer as \textbf{LoopWriter-4B}. Representation consistency aligns inference with optimization: the selected instance keypoints determine the model input and decomposed reward, while their weights are inherited from memory-based reliability estimates. An external controller and evaluator construct and validate these keypoints, while policy optimization updates the writer using the resulting requirement representation and reward.

\textbf{Keypoint-conditioned supervised initialization.}
Each instance pairs $x_q=[q;\hat{\mathcal{K}}(q)]$ with a reference response $o$. The writer is first optimized by
\begin{equation}
\label{eq:sft}
\mathcal{L}_{\mathrm{sft}}(\theta)
=-\,\mathbb{E}_{(x_q,o)\sim\mathcal{D}_{\mathrm{sft}}}
\sum_{t=1}^{|o|}
\log\pi_\theta(o_t\mid x_q,o_{<t}),
\end{equation}
This objective teaches the model to interpret keypoints as composition constraints and initializes a stable policy for subsequent exploration.

\textbf{Reliability-weighted keypoint reward.}
Let $\mathcal{K}^{\mathrm{val}}(q)\subseteq\hat{\mathcal{K}}(q)$ denote the validated keypoints selected for a training round. For each sampled response $y$, the evaluator jointly assesses their satisfaction and returns scores $\chi_i(y,q)$. The reward is
\begin{equation}
\label{eq:reward}
r(q,y)
=
\frac{\sum_{k_i\in\mathcal{K}^{\mathrm{val}}(q)}
s_i\,\chi_i(y,q)}
{\sum_{k_i\in\mathcal{K}^{\mathrm{val}}(q)}s_i}.
\end{equation}
Reliability weights preserve the contribution of valid requirements even when satisfaction is low. Provisional keypoints can condition generation but enter the reward only after validation. At the start of each optimization round, the controller caches the selected keypoints and their reliability weights. Every response in the group is scored against this fixed set. Verification evidence from the round subsequently updates memory and ontology, and the revised states are used in later rounds.

Writing rewards are assigned to complete responses, so we use the sequence level clipped objective of GSPO~\cite{zheng2025group}. For a group $\{y_g\}_{g=1}^{G}$ sampled from $\pi_{\theta_{\mathrm{old}}}$, we optimize
\begin{equation}
\begin{aligned}
\mathcal{J}_{\mathrm{RL}}(\theta)
=&~
\mathbb{E}\!\Bigg[
\frac{1}{G}\sum_{g=1}^{G}
\min\!\Bigl(
\rho_g\widehat{A}_g, \\
&
~\operatorname{clip}\!\left(
\rho_g,1-\varepsilon_{\mathrm{l}},
1+\varepsilon_{\mathrm{h}}
\right)\widehat{A}_g
\Bigr)
\Bigg],
\end{aligned}
\end{equation}
where
\begin{equation}
\begin{aligned}
\rho_g
&=
\exp\!\left[
\frac{1}{|y_g|}
\sum_{t=1}^{|y_g|}
\log
\frac{\pi_\theta(y_{g,t}\mid x_q,y_{g,<t})}
{\pi_{\theta_{\mathrm{old}}}(y_{g,t}\mid x_q,y_{g,<t})}
\right],
\\
\widehat{A}_g
&=\frac{r_g-\bar r}{s_r+\delta}.
\end{aligned}
\end{equation}
Here $r_g=r(q,y_g)$, and $\bar r$ and $s_r$ are the mean and standard deviation within the group. Sequence level ratios align the optimization unit with the granularity of the writing reward and reduce instability from isolated token level ratios in long generations. We additionally apply length limits, dynamic resampling of degenerate groups, gradient norm clipping, and learning rate warmup.

\begin{table*}[t]
\centering
\resizebox{0.93\textwidth}{!}{%
\begin{tabular}{lccccccccccccc}
\toprule
\multirow{2}{*}{\textbf{Models}} & \multirow{2}{*}{\textbf{Overall}} & \multicolumn{6}{c}{\textbf{Domains}} & \multicolumn{6}{c}{\textbf{Requirements}}    \\
\cmidrule(lr){3-8}
\cmidrule(lr){9-14}
 & & \textbf{D1} & \textbf{D2} & \textbf{D3} & \textbf{D4} &\textbf{D5} & \textbf{D6} & \textbf{R1} & \textbf{C1} &\textbf{R2} & \textbf{C2} & \textbf{R3} & \textbf{C3} \\
\midrule
\addlinespace[1pt]	
\rowcolor{black!12} \multicolumn{14}{l}{\textbf{Mid-Scale General Models}} \\
\addlinespace[1pt]
\quad Mistral-Large-Instruct & 0.764 & 0.77 & 0.76 & 0.78 & 0.73 & 0.79 & 0.76 & 0.77 & 0.82 & 0.77 & 0.87 & 0.77 & 0.79 \\
\quad Llama-3.3-70B-Instruct & 0.701 & 0.70 & 0.69 & 0.70 & 0.68 & 0.73 & 0.73 & 0.71 & 0.78 & 0.71 & 0.82 & 0.70 & 0.72 \\
\quad Qwen2.5-72B-Instruct & 0.743 & 0.77 & 0.74 & 0.76 & 0.69 & 0.78 & 0.73 & 0.75 & 0.79 & 0.76 & 0.86 & 0.74 & 0.75 \\
\quad Qwen3-32B & 0.788 & 0.78 & 0.77 & 0.79 & 0.79 & 0.80 & 0.81 & 0.80 & 0.84 & 0.79 & 0.86 & 0.79 & 0.80 \\
\midrule
\addlinespace[1pt]	
\rowcolor{black!12} \multicolumn{14}{l}{\textbf{Large-Scale General Models}} \\
\addlinespace[1pt]	
\quad DeepSeek-R1 & 0.774 & 0.77 & 0.75 & 0.77 & 0.79 & 0.78 & 0.81 & 0.79 & 0.84 & 0.78 & 0.85 & 0.78 & 0.75 \\
\quad DeepSeek-V3 & 0.745 & 0.74 & 0.73 & 0.74 & 0.76 & 0.74 & 0.78 & 0.77 & 0.82 & 0.75 & 0.84 & 0.74 & 0.72 \\
\quad DeepSeek-V3.1 & 0.795 & 0.80 & 0.79 & 0.78 & 0.82 & 0.79 & 0.80 & 0.80 & 0.84 & 0.80 & 0.88 & 0.80 & 0.81 \\
\quad DeepSeek-V3.2-Exp & 0.796 & 0.80 & 0.78 & 0.77 & 0.83 & 0.81 & 0.80 & 0.81 & 0.84 & 0.80 & 0.88 & 0.81 & 0.83 \\
\quad Qwen3-235B-A22B & 0.806 & 0.80 & 0.79 & 0.79 & 0.82 & 0.82 & 0.81 & 0.82 & 0.85 & 0.80 & 0.87 & 0.81 & 0.82 \\
\quad DeepSeek-V4-Flash & 0.823 & 0.81 & 0.82 & 0.81 & 0.83 & 0.84 & 0.83 & 0.83 & 0.86 & 0.83 & 0.88 & 0.83 & 0.82 \\
\quad GLM-5 & 0.810 & 0.79 & 0.80 & 0.81 & 0.82 & 0.83 & 0.82 & 0.82 & 0.85 & 0.82 & 0.88 & 0.81 & 0.81 \\
\quad GLM-5.1 & 0.837 & 0.82 & 0.83 & 0.83 & 0.86 & 0.85 & 0.84 & 0.85 & 0.87 & 0.84 & 0.89 & 0.84 & 0.83 \\
\quad Kimi-K2.6 & \underline{0.850} & 0.83 & 0.84 & 0.85 & 0.87 & 0.87 & 0.86 & 0.86 & 0.88 & 0.85 & 0.89 & 0.84 & 0.83 \\
\midrule
\addlinespace[1pt]	
\rowcolor{black!12} \multicolumn{14}{l}{\textbf{Small-Scale or Task-Specific Models}} \\
\addlinespace[1pt]
\quad Qwen3-4B & 0.681 & 0.69 & 0.69 & 0.69 & 0.64 & 0.70 & 0.68 & 0.69 & 0.75 & 0.70 & 0.82 & 0.67 & 0.73 \\
\quad Suri-I-ORPO-7B & 0.497 & 0.56 & 0.53 & 0.50 & 0.41 & 0.50 & 0.51 & 0.48 & 0.52 & 0.50 & 0.54 & 0.45 & 0.40 \\
\quad LongWriter-8B & 0.627 & 0.64 & 0.64 & 0.63 & 0.60 & 0.65 & 0.60 & 0.63 & 0.74 & 0.63 & 0.67 & 0.63 & 0.68 \\
\quad WritingBench-7B & 0.744 & 0.74 & 0.72 & 0.75 & 0.73 & 0.77 & 0.77 & 0.75 & 0.84 & 0.76 & 0.81 & 0.74 & 0.72 \\
\quad SuperWriter-7B & 0.756 & 0.75 & 0.75 & 0.75 & 0.75 & 0.79 & 0.77 & 0.77 & 0.81 & 0.76 & 0.84 & 0.76 & 0.73 \\
\quad LongWriter-Zero-32B & 0.802 & 0.81 & 0.80 & 0.80 & 0.79 & 0.83 & 0.81 & 0.81 & 0.84 & 0.81 & 0.87 & 0.80 & 0.83 \\
\rowcolor{black!7} \quad  LoopWriter-4B & \textbf{0.871} & 0.87 & 0.88 & 0.86 & 0.87 & 0.89 & 0.87 & 0.87 & 0.89 & 0.88 & 0.93 & 0.87 & 0.86 \\
\rowcolor{black!7} \quad\quad\quad  w/o Ontology & 0.848 & 0.86 & 0.85 & 0.84 & 0.82 & 0.87 & 0.86 & 0.85 & 0.87 & 0.85 & 0.91 & 0.84 & 0.82 \\
\rowcolor{black!7} \quad\quad\quad  w/o Keypoint & 0.822 & 0.84 & 0.84 & 0.81 & 0.79 & 0.83 & 0.83 & 0.82 & 0.85 & 0.83 & 0.89 & 0.83 & 0.83 \\
\bottomrule
\end{tabular}%
}
\caption{WritingBench results across six domains and three constraint classes. Overall denotes the aggregate score. Domains are Academic \& Engineering (D1), Finance \& Business (D2), Politics \& Law (D3), Literature \& Art (D4), Education (D5), and Advertising \& Marketing (D6). R1, R2, and R3 report overall scores for requests with style, format, and length constraints; C1, C2, and C3 report scores on the corresponding criteria.}
\label{main-performance1}
\end{table*}

\begin{table*}[t]
\centering
\setlength{\tabcolsep}{3pt}
\resizebox{0.93\textwidth}{!}{%
\begin{tabular}{lcccccccccccc}
\toprule
\multirow{2}{*}{\textbf{Model}} & \multicolumn{2}{c}{\textbf{Overall}} & \multicolumn{2}{c}{\textbf{OEQA}} & \multicolumn{2}{c}{\textbf{Summ}} & \multicolumn{2}{c}{\textbf{Chat}} & \multicolumn{2}{c}{\textbf{TC}} & \multicolumn{2}{c}{\textbf{HTG}} \\
\cmidrule(lr){2-3}\cmidrule(lr){4-5}\cmidrule(lr){6-7}\cmidrule(lr){8-9}\cmidrule(lr){10-11}\cmidrule(lr){12-13}
 & \textbf{Score} & \textbf{Length} & \shortstack{\textbf{DS-}\\\textbf{V3.2}} & \shortstack{\textbf{Qwen3-}\\\textbf{235B}} & \shortstack{\textbf{DS-}\\\textbf{V3.2}} & \shortstack{\textbf{Qwen3-}\\\textbf{235B}} & \shortstack{\textbf{DS-}\\\textbf{V3.2}} & \shortstack{\textbf{Qwen3-}\\\textbf{235B}} & \shortstack{\textbf{DS-}\\\textbf{V3.2}} & \shortstack{\textbf{Qwen3-}\\\textbf{235B}} & \shortstack{\textbf{DS-}\\\textbf{V3.2}} & \shortstack{\textbf{Qwen3-}\\\textbf{235B}} \\
\midrule
Qwen3-4B & 0.663 & 1,626.61 & 0.55 & 0.70 & 0.74 & 0.72 & 0.65 & 0.63 & 0.62 & 0.68 & 0.66 & 0.70 \\
WritingBench-7B & 0.672 & 1,012.63 & 0.55 & 0.70 & 0.63 & 0.68 & 0.62 & 0.63 & 0.65 & 0.75 & 0.72 & 0.78 \\
SuperWriter-7B & 0.620 & 9,497.69 & 0.48 & 0.67 & 0.52 & 0.67 & 0.57 & 0.56 & 0.63 & 0.68 & 0.70 & 0.74 \\
LongWriter-Zero-32B & \underline{0.737} & 2,711.94 & 0.77 & 0.84 & 0.67 & 0.67 & 0.69 & 0.72 & 0.66 & 0.73 & 0.78 & 0.84 \\
\rowcolor{black!7} LoopWriter-4B & \textbf{0.749} & 2,766.82 & 0.74 & 0.81 & 0.72 & 0.76 & 0.66 & 0.67 & 0.69 & 0.78 & 0.79 & 0.86 \\
\bottomrule
\end{tabular}%
}
\caption{HelloBench results for open ended question answering (OEQA), summarization (Summ), dialogue generation (Chat), text completion (TC), and heuristic text generation (HTG). DS-V3.2 and Qwen3-235B denote the judges DeepSeek-V3.2-Exp and Qwen3-235B-A22B. Overall Score aggregates unrounded scores from both judges; Length is the mean generated word count.}
\label{main-performance2}
\end{table*}

\section{Experiments}
We structure the experiments around three research questions. \textbf{RQ1:} How effectively does explicit and evolving requirement guidance improve a compact writer relative to larger general models and systems specialized for writing? \textbf{RQ2:} How do evaluator choice and decoding settings affect the observed performance? \textbf{RQ3:} Does the LoopWriter framework provide transferable requirement guidance across responder models, and how does this guidance compare with human curated criteria?

\subsection{Experimental Setup}
\textbf{Datasets and evaluation.} We evaluate LoopWriter on two complementary benchmarks. \textbf{WritingBench}~\cite{wu2025writingbench} serves as the primary benchmark for general writing. It covers practical writing requests spanning six domains and 100 subdomains, with requirements concerning style, format, and length. The primary WritingBench scores are obtained with its released critic, which evaluates responses against criteria defined for each request. We divide the ten point criterion scores by 10 to report results in $[0,1]$. \textbf{HelloBench}~\cite{que2024hellobench} evaluates long text generation across five task types using DeepSeek-V3.2-Exp and Qwen3-235B-A22B as independent judges. Both judges apply the HelloEval checklist and its criterion weights. We also assess evaluator robustness on WritingBench using two additional model judges and human assessment.

\textbf{Implementation Details.} LoopWriter-4B is initialized from Qwen3-4B~\cite{yang2025qwen3} and trained on the same prompt pool and split as LongWriter-Zero~\cite{wu2025longwriter}. Qwen3-32B, operating in reasoning mode, mines keypoints and evolves the ontology. During reinforcement learning, the same model assesses keypoint satisfaction and validity and provides supporting evidence. The resulting memory entries are indexed using BGE-M3 embeddings~\cite{chen2024bge}. Supervised fine-tuning is conducted with LLaMA-Factory~\cite{zheng2024llamafactory}, followed by reinforcement learning with MS-Swift~\cite{zhao2025swift}. Memory and ontology are constructed from the training corpus and frozen for evaluation. Prompt specific mining, retrieval, and requirement completion use these fixed states. Before evaluation, instances in each benchmark are randomly shuffled and assessed under a unified protocol. We report the average performance of LoopWriter-4B over three independent runs. Unless otherwise specified, all response models use a temperature of 0.7 and a top-$p$ value of 1.0. All experiments are conducted on NVIDIA A800 GPUs with 80 GB of memory.

\subsection{Main Results (RQ1)}

Table~\ref{main-performance1} reports the results on WritingBench. LoopWriter-4B achieves the highest overall score of 0.871, exceeding the strongest general model, Kimi-K2.6, by 0.021 and the strongest specialized writing model, LongWriter-Zero-32B, by 0.069. The improvement over its Qwen3-4B backbone is 0.190 at the same writer size. LoopWriter-4B also outperforms task-specific models in paired one-sided $t$-tests, with statistical significance retained after Bonferroni correction (all adjusted $p<0.05$). The gains span multiple domains and constraint types. Removing the ontology reduces the overall score to 0.848, while removing keypoint guidance reduces it to 0.822. These changes correspond to decreases of 0.023 and 0.049, respectively. The larger decrease when keypoint guidance is removed indicates its central role in the evaluated system, while the ontology ablation supports the additional contribution of reusable task knowledge.

Table~\ref{main-performance2} extends the comparison to HelloBench. LoopWriter-4B achieves the highest overall score of 0.749, exceeding LongWriter-Zero-32B by 0.012 and its Qwen3-4B backbone by 0.086. Its mean response length is 2,767 words, close to LongWriter-Zero-32B at 2,712 words, while SuperWriter-7B produces 9,498 words with an overall score of 0.620. LoopWriter-4B leads text completion and heuristic text generation under both judges, with scores of 0.69 and 0.78 for text completion and 0.79 and 0.86 for heuristic text generation. In summarization, it leads under Qwen3-235B-A22B and ranks second under DeepSeek-V3.2-Exp. LongWriter-Zero-32B leads open ended question answering and dialogue generation under both judges. These results show gains across several task types at a response length comparable to the strongest baseline.

\subsection{Evaluator and Decoding Sensitivity (RQ2)}
\begin{figure}[t]
    \centering
    \includegraphics[width=0.47\textwidth]{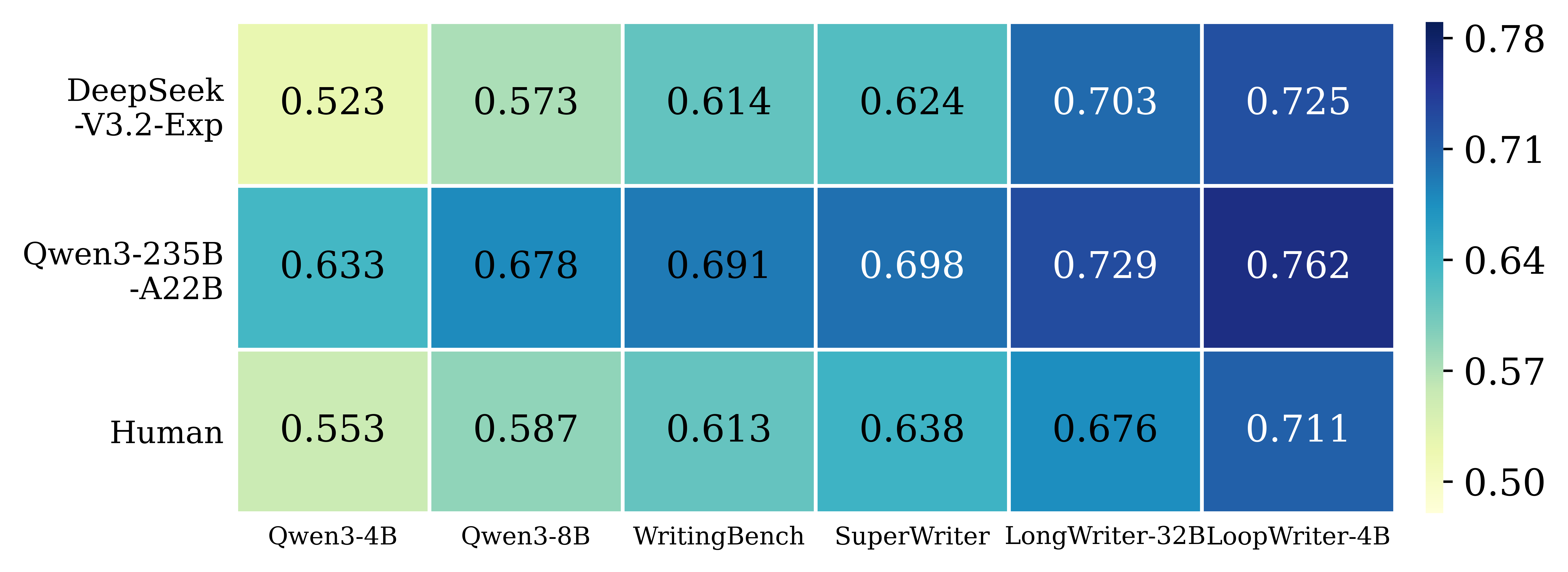}
    \caption{Evaluation robustness of LoopWriter across independent judges on WritingBench.}
    \label{fig:heatmap_eval}
\end{figure}

Figure~\ref{fig:heatmap_eval} compares six writing models on WritingBench using DeepSeek-V3.2-Exp, Qwen3-235B-A22B, and human assessment. LoopWriter-4B records the highest aggregate score in each setting, with scores of 0.725, 0.762, and 0.711, respectively. The corresponding margins over LongWriter-Zero-32B, abbreviated as LongWriter-32B in the figure, are 0.022, 0.033, and 0.035. All three evaluators produce the same model ranking despite differences in absolute scores. The consistency across model and human assessments supports the robustness of the observed gains to evaluator choice.

\begin{figure}[t]
    \centering
    \includegraphics[width=0.47\textwidth]{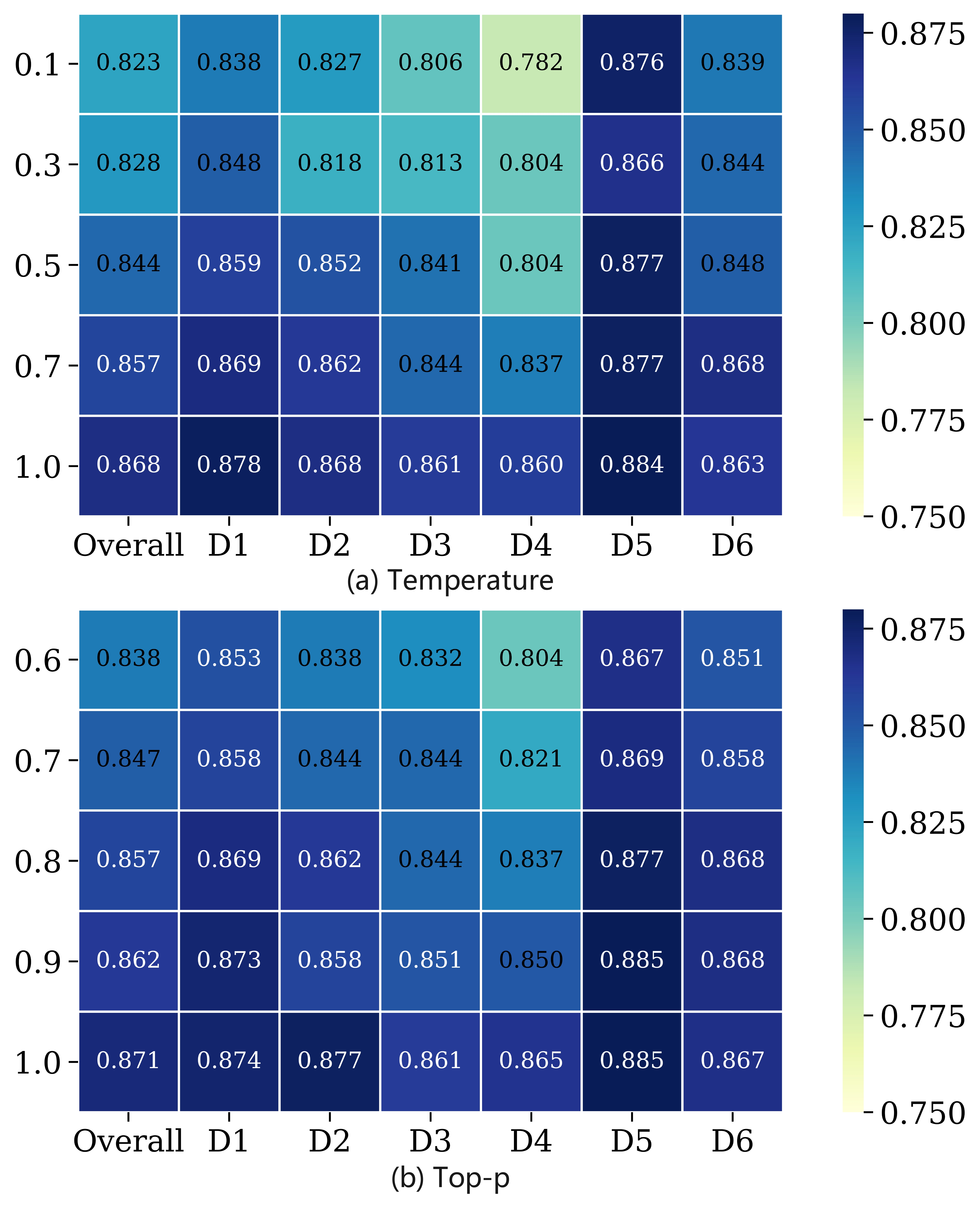}
    \caption{Decoding sensitivity of LoopWriter-4B.}
    \label{fig:temp_top}
\end{figure}

Figure~\ref{fig:temp_top} further examines decoding sensitivity. Increasing the temperature from 0.1 to 1.0 raises the overall score from 0.823 to 0.868, while increasing the nucleus sampling parameter from 0.6 to 1.0 raises it from 0.838 to 0.871. Within these ranges, greater sampling diversity generally improves aggregate performance. Overall scores remain above 0.82 throughout, and the largest tested value in each sweep yields the highest aggregate score.

\begin{table}[t]
\centering
\resizebox{0.47\textwidth}{!}{%
\begin{tabular}{lccccccc}
\toprule
\multirow{2}{*}{\textbf{Models}} & \multirow{2}{*}{\textbf{Overall}} & \multicolumn{6}{c}{\textbf{Domains}}    \\
\cmidrule(lr){3-8}
 & & \textbf{D1} & \textbf{D2} & \textbf{D3} & \textbf{D4} &\textbf{D5} & \textbf{D6}  \\
\midrule
\addlinespace[1pt]	
\rowcolor{black!12} \multicolumn{8}{l}{\textbf{DeepSeek-V3.2-Exp as a Responder}} \\
\addlinespace[1pt]
\quad Direct Answering & 0.796 & 0.796 & 0.777 & 0.774 & 0.828 & 0.810 & 0.804 \\
\quad Human-curated & 0.840 & 0.827 & 0.832 & 0.833 & 0.860 & 0.853 & 0.841 \\
\rowcolor{black!7} \quad LoopWriter & 0.842 & 0.833 & 0.831 & 0.835 & 0.859 & 0.853 & 0.851 \\
\midrule
\addlinespace[1pt]	
\rowcolor{black!12} \multicolumn{8}{l}{\textbf{Kimi-K2.6 as a Responder}} \\
\addlinespace[1pt]	
\quad Direct Answering & 0.850 & 0.830 & 0.838 & 0.848 & 0.866 & 0.871 & 0.861 \\
\quad Human-curated & 0.861 & 0.852 & 0.859 & 0.851 & 0.876 & 0.872 & 0.863 \\
\rowcolor{black!7} \quad LoopWriter & 0.863 & 0.853 & 0.863 & 0.855 & 0.877 & 0.874 & 0.859 \\
\bottomrule
\end{tabular}%
}
\caption{Cross-responder transferability of LoopWriter.}
\label{main-performance4}
\end{table}

\subsection{Transferable Guidance of LoopWriter (RQ3)}
Table~\ref{main-performance4} evaluates whether the LoopWriter framework can improve generation across different responder models. For each prompt, LoopWriter constructs instance keypoints using prompt evidence, memory retrieval, and ontology guided completion, then conditions the responder on the selected requirements. Verification follows response generation. Applying LoopWriter improves DeepSeek-V3.2-Exp from 0.796 to 0.842 and Kimi-K2.6 from 0.850 to 0.863. The human curated condition supplies criteria manually edited and verified by human annotators and achieves scores of 0.840 and 0.861, respectively. Both guidance conditions use the same requests, with either human curated criteria or LoopWriter keypoints supplied to the responder. LoopWriter exceeds these scores by 0.002 for each responder, indicating comparable performance from automatically constructed guidance. These gains support transfer across responders with different base capabilities.

\section{Conclusion}
This work reframes generative writing as the continual refinement of explicit requirement knowledge. LoopWriter connects prompt specific objectives with reusable task regularities through a keypoint memory and task ontology, updating both from verification evidence. Experiments on WritingBench and HelloBench show that LoopWriter-4B achieves the highest overall scores among the evaluated systems. Ablation results support the complementary roles of instance keypoints and ontology evolution. Across responders, the learned requirement guidance yields performance comparable to human curated criteria.

\section*{Acknowledgments}
This research was supported by Huawei's AI Hundred Schools Program and benefited from the use of Huawei Cloud services.

\bibliography{aaai2027}

\end{document}